\documentclass[10pt,twocolumn,letterpaper]{article}
\usepackage{iftex}
\ifPDFTeX\pdfoutput=1\fi
\ifXeTeX\PassOptionsToPackage{xetex}{hyperref}\fi
\usepackage[T1]{fontenc}
\usepackage{times,graphicx,amsmath,amssymb,booktabs}
\usepackage[dvipsnames]{xcolor}
\usepackage[numbers,sort&compress]{natbib}
\usepackage[labelsep=period,font=small]{caption}
\usepackage[hyphens]{url}
\usepackage{enumitem,microtype,placeins,etoolbox}
\definecolor{linkblue}{rgb}{0.21,0.49,0.74}
\usepackage[pagebackref,breaklinks,colorlinks,allcolors=linkblue]{hyperref}
\usepackage[capitalize]{cleveref}
\crefname{section}{Sec.}{Secs.}
\Crefname{section}{Section}{Sections}
\crefname{table}{Table}{Tables}
\Crefname{table}{Table}{Tables}

\setlist[itemize]{nosep,leftmargin=*}

\makeatletter
\renewcommand{\@maketitle}{%
  \newpage\null\vspace{.375in}%
  \begin{center}
    {\Large\bfseries\@title\par}
    \vspace*{24pt}%
    {\large\setlength{\lineskip}{.5em}\begin{tabular}[t]{c}\@author\end{tabular}\par}
    \vspace{.5em}\vspace*{12pt}%
  \end{center}}
\renewcommand{\@seccntformat}[1]{\csname the#1\endcsname.\nobreakspace}
\renewcommand{\section}{\@startsection{section}{1}{0pt}%
  {-10pt plus -2pt minus -2pt}{7pt}{\normalfont\large\bfseries}}
\renewcommand{\subsection}{\@startsection{subsection}{2}{0pt}%
  {-8pt plus -2pt minus -2pt}{5pt}{\normalfont\fontsize{11}{12}\selectfont\bfseries}}
\makeatother
\renewenvironment{abstract}
  {\centerline{\large\bfseries\abstractname}\vspace*{12pt}\noindent\itshape\ignorespaces}
  {\vspace*{12pt}}

\apptocmd{\thebibliography}{\renewcommand{\newblock}{\unskip\space}}{}{}

\newcommand{\PaperTitle}{AniHarness: Closed-Loop Refinement for Sparse-Sketch Animation Generation}
\title{\texorpdfstring{\resizebox{\textwidth}{!}{\PaperTitle}}{\PaperTitle}}

\author{%
  Yuxiao Huang\textsuperscript{1}\quad
  Yewei Wu\textsuperscript{1}\quad
  Jirui Dai\textsuperscript{1}\quad
  Yongyong Chen\textsuperscript{1,*}\\
  Haijin Zeng\textsuperscript{1}\quad
  Xiangyu Xu\textsuperscript{2}\quad
  Ming Li\textsuperscript{3,*}\\[2pt]
  \small\textsuperscript{1}\,Harbin Institute of Technology, Shenzhen\qquad
  \textsuperscript{2}\,Xi'an Jiaotong University\\
  \small\textsuperscript{3}\,The Chinese University of Hong Kong, Shenzhen\\
  \footnotesize\textsuperscript{*}\,Corresponding authors.}
\date{}
\hypersetup{%
  pdftitle={\PaperTitle},
  pdfauthor={Yuxiao Huang, Yewei Wu, Jirui Dai, Yongyong Chen, Haijin Zeng, Xiangyu Xu, Ming Li}}

\begin{document}
\twocolumn[{
  \renewcommand{\twocolumn}[1][]{#1}
  \maketitle
  \vspace{-16pt}
  \begin{minipage}{\textwidth}
    \centering
    \includegraphics[width=\textwidth]{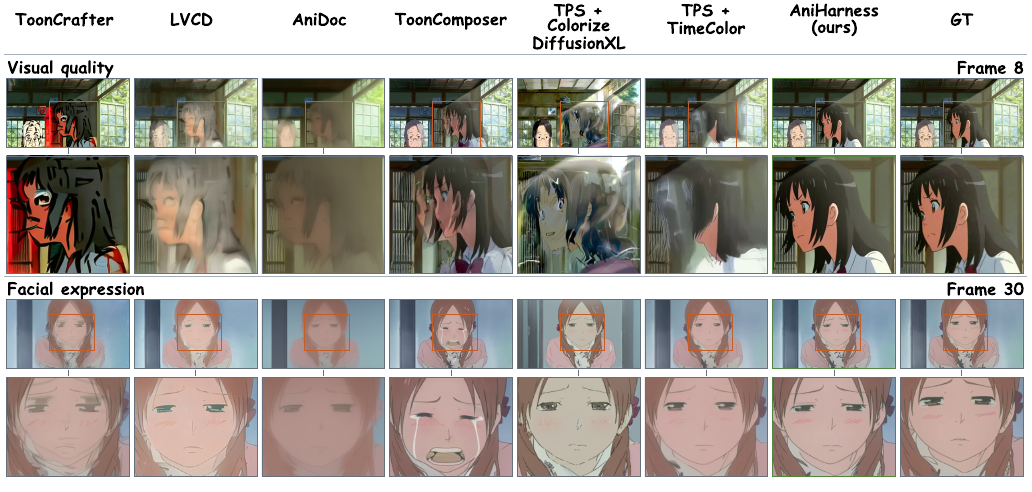}
    \captionsetup{hypcap=false}
    \captionof{figure}[Sparse-sketch animation comparison.]{\textbf{Visual comparison with six animation generation pipelines.}
Full frames and matched enlarged regions show cleaner facial contours (top) and an expression closer to the source video (bottom) with AniHarness under sparse sketch guidance.
}
    \label{fig:teaser}
  \end{minipage}
  \par\vspace{20pt}
}]

\raggedbottom
\begin{abstract}
Open-loop sketch animation pipelines synthesize vivid animations from sketch and text prompts.
However, conflicting text-sketch guidance and imbalanced sketch conditioning can impair motion coherence and introduce visual noise, while output defects persist without corrective feedback.
Therefore, we propose AniHarness, an agentic, closed-loop inference framework for sparse-sketch animation generation with a vision-language model as director.
To reconcile conflicting guidance, the director revises prompts using temporally indexed sketches and the colored first frame.
To mitigate visual noise, video review and inspection near sketch keyframes guide parameter adjustments and optional non-local means filtering.
To provide corrective feedback, the director diagnoses defects and compares each candidate video with the current best video, weighing defect reduction against motion coherence and visual detail.
This feedback guides selection, corrections, and stopping under a fixed review budget.
Across development clips, an outer loop uses feedback from completed runs to refine condition-action rules without modifying model weights.
Experiments show improved perceptual fidelity on OpenAnimate, while PKBench comparisons illustrate coherent transitions from the colored first frame to hand-drawn endpoint poses with reduced visual noise.
\end{abstract}

\section{Introduction}
\label{sec:intro}

Sparse-sketch-conditioned 2D animation generation synthesizes full-color videos from a colored first frame and temporally indexed sketch keyframes~\cite{meng2025anidoc,li2026tooncomposer}.
Combining inbetweening and colorization reduces labor-intensive drawing and coloring while preserving artistic control over key poses and timing~\cite{siyao2021animeinterp,shi2023reference,xing2024tooncrafter}.

\suppressfloats[t]
\begin{figure}[t]
  \centering
  \includegraphics[width=\linewidth]{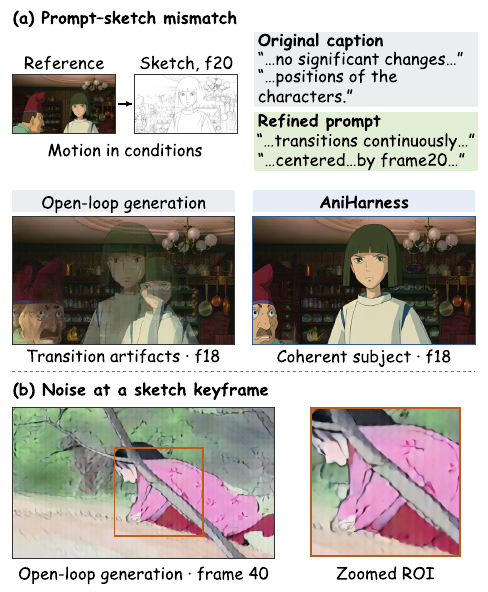}
  \caption{\textbf{Failure cases of open-loop sketch animation.}
  (a) Revising a stationary-position prompt to match changing sketch poses reduces transition artifacts.
  (b) Structured noise near a sketch keyframe.}
  \label{fig:motivation}
\end{figure}

Recent animation models strengthen appearance transfer and sketch conditioning.
ToonCrafter interpolates cartoon frames~\cite{xing2024tooncrafter}, while LVCD colorizes dense sketch sequences~\cite{huang2024lvcd}.
AniDoc extends colorization to sparse endpoint sketches~\cite{meng2025anidoc}; ToonComposer unifies inbetweening and colorization with sketches at arbitrary temporal positions~\cite{li2026tooncomposer}.
TimeColor concatenates color references with sketch-video latents for temporally consistent colorization~\cite{sadihin2026timecolor}.
However, conflicting text--sketch guidance and imbalanced sketch conditioning can still cause motion discontinuities and visual noise.
In Fig.~\ref{fig:motivation}a, revising a stationary-position prompt to match changing sketch poses reduces transition artifacts.
As shown in Fig.~\ref{fig:motivation}b, we also found experimentally that imbalanced sketch conditioning can introduce visual noise near sparse sketch keyframes.
These issues depend on how conditions are organized and used, not solely on the generative model.
Open-loop pipelines leave such conditioning decisions uncorrected because they do not \mbox{use generated-video feedback.}

Addressing these limitations poses three coupled challenges.
Prompt correction must align actions and timing with sparse visual conditions without changing intended content~\cite{cheng2025vpo}.
Noise suppression must preserve motion, fine contours, and temporal coherence~\cite{buades2005nlm,tassano2020fastdvdnet}.
Corrective feedback must localize defects, choose an operation, and assess its benefit despite difficult temporal errors~\cite{chinchure2026spotlight}, weighing motion, appearance, and condition adherence together~\cite{huang2024vbench}.
\looseness=1

To address these challenges, we propose \textbf{AniHarness}, an agentic inference harness for closed-loop refinement of sparse-sketch-conditioned 2D animation.
Instead of treating animation synthesis as one-shot generation, AniHarness uses GPT-6.1 Sol~\cite{openai2026gpt61sol} to direct a feedback-driven loop that coordinates generation, evaluation, and refinement around ToonComposer~\cite{li2026tooncomposer}.
To reconcile conflicting guidance, the director identifies supported appearance, actions, and timing from the colored first frame and sketches, then revises conflicting descriptions into a grounded prompt core.
To mitigate visual noise, video-level review and inspection near sketch keyframes guide parameter adjustments, including sketch-conditioning strength, and optional non-local means filtering~\cite{buades2005nlm} of full frames within selected temporal windows. To provide corrective feedback, a unified review diagnoses each candidate and compares it with the current best video, balancing defect reduction, motion coherence, and visual detail.
Feedback guides selection, correction, and stopping under fixed review budgets.
Across development clips, an updater uses completed-run feedback to propose condition--action rule updates, checked through supporting evidence, policy replay, and execution-based confirmation before adoption.
Both loops keep model weights fixed.
OpenAnimate~\cite{zhang2026instanceanimator} provides extracted animation clips with ground-truth videos for fidelity evaluation~\cite{wang2004ssim,zhang2018lpips,ding2022dists}.
PKBench~\cite{li2026tooncomposer} represents an artist-drawn animation setting with sparse keyframes and color references but no paired full-color reference videos.
Reference-based metrics, VBench~\cite{huang2024vbench}, and visual comparisons show improved fidelity on OpenAnimate and coherent transitions toward hand-drawn endpoint poses on PKBench.

We make three contributions:
\begin{itemize}
  \item \textbf{AniHarness is the first agentic inference harness for 2D animation generation from sparse sketch keyframes.} It closes the loop through video assessment, corrective generation, filtering, and candidate selection.
  \item We coordinate sketch-grounded prompt refinement, parameter control, and optional filtering. Comparative review guides corrections that balance motion coherence and visual detail under a fixed review budget.
  \item We refine executable condition--action rules from completed-run feedback. OpenAnimate and PKBench experiments demonstrate improved perceptual fidelity and coherent motion under sparse sketch guidance.
\end{itemize}

\section{Related Work}
\label{sec:related}

\paragraph{Sparse-Sketch Animation Generation.}
Inbetweening recovers intermediate motion through region matching and warping in AnimeInterp and EISAI~\cite{siyao2021animeinterp,chen2022eisai}, line correspondence~\cite{siyao2023animeinbet,zhu2025tps}, or video diffusion priors~\cite{xing2024tooncrafter}.
Reference-based colorization transfers appearance to images~\cite{shi2023reference,liu2025manganinja,yan2026colorizediffusionxl} or temporally consistent sketch sequences~\cite{huang2024lvcd,sadihin2026timecolor}; Uni-Animator unifies image and video colorization~\cite{chen2026unianimator}.
Joint methods synthesize color and motion from sparse endpoint sketches in AniDoc~\cite{meng2025anidoc} or arbitrary temporal anchors in ToonComposer~\cite{li2026tooncomposer}.
Training-free methods refine initial noise~\cite{wu2024freeinit} or optimize latents under frame constraints~\cite{jang2026frameguidance}.
AniHarness uses generated-video feedback to coordinate prompt refinement, parameter adjustment, \mbox{and temporal-window filtering.}

\paragraph{Visual Quality Assessment and Correction.}
Quality estimators assess technical and aesthetic distortions~\cite{wu2022fastvqa,wu2023dover}, while generative-video benchmarks measure motion, appearance, and condition adherence~\cite{huang2024vbench,liu2024evalcrafter}.
Learned judges approximate human ratings~\cite{he2024videoscore,he2025videoscore2}; diagnostic evaluations localize errors and compare candidates~\cite{chinchure2026spotlight,jia2026raveneval}.
Feedback-driven correction revises prompts and generation settings~\cite{huang2026genmac,long2026vista} or regenerates local regions~\cite{lee2026videorepair}.
Quality feedback supports training-time preference alignment~\cite{zhu2025animereward} and script or storyboard refinement~\cite{zhang2026manga2animate}.
Restoration exploits patch similarity~\cite{buades2005nlm,dabov2007bm3d}, learned temporal denoising~\cite{tassano2020fastdvdnet}, or agent-directed model scheduling~\cite{zhu2025agenticir}.
AniHarness compares generated and filtered videos to balance defect suppression, motion coherence, and detail preservation.

\paragraph{Agentic Harness Self-Improvement.}
Within-task refinement uses self-critique or tool-supported verification~\cite{madaan2023selfrefine,gou2024critic}.
Experience reuse stores reflections, insights, and workflows~\cite{shinn2023reflexion,zhao2024expel,wang2025agentworkflowmemory}, while context engineering maintains structured strategy documents~\cite{zhang2026ace}.
DSPy and GEPA optimize prompts and modular pipelines~\cite{khattab2024dspy,agrawal2026gepa}, whereas workflow search and harness optimization revise orchestration~\cite{zhang2025aflow,lee2026metaharness}.
Video-specific systems improve evidence-processing workflows for long-video understanding~\cite{cui2026metavideoagent,xu2026videoharnessrsi} and reusable skills for generation~\cite{wei2026videoweaver}.
AniHarness updates executable condition--action rules governing prompts, parameters, and filtering from completed-run feedback.
Its outer loop checks supporting feedback and replays proposed policies before reuse, keeping \mbox{model weights fixed.}
\looseness=1

\section{Method}
\label{sec:method}
\begin{figure*}[t]
  \centering
  \captionsetup{skip=3pt}
  \includegraphics[width=0.96\textwidth]{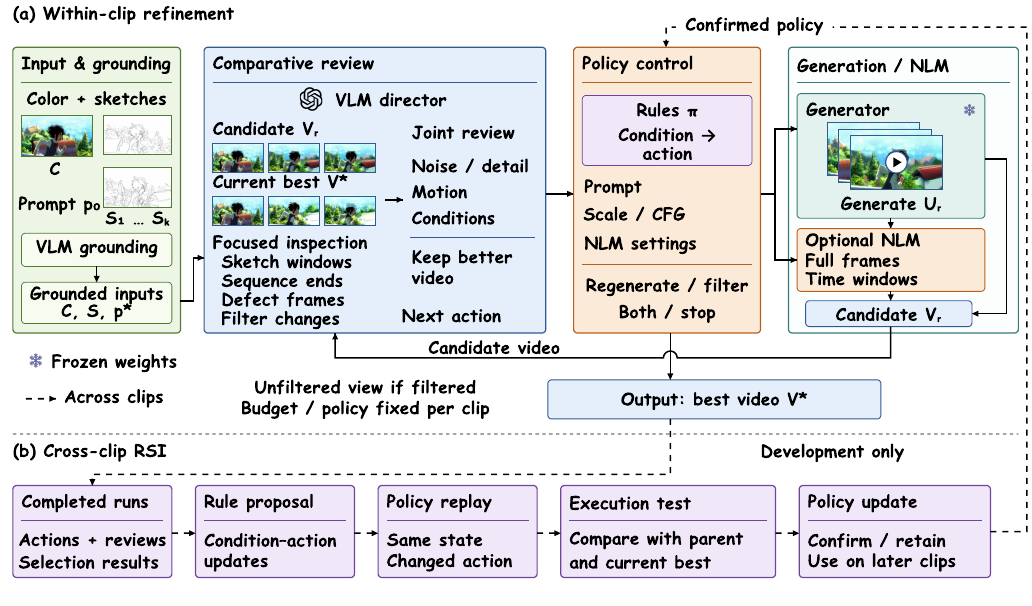}
  \caption{\textbf{Overview of AniHarness.}
  (a) Full-sequence review and focused inspection guide prompt refinement, parameter adjustment, and optional NLM filtering.
  (b) Completed-run feedback updates executable condition--action rules through replay and execution-based confirmation, transferring confirmed rules to subsequent clips without changing model weights.}
  \label{fig:framework}
\end{figure*}

We propose AniHarness, the first agentic inference harness for 2D animation generation from sparse sketch keyframes.
Its within-clip loop (Fig.~\ref{fig:framework}a) combines sketch-grounded prompt refinement (\cref{sec:grounding}), comparative video evaluation (\cref{sec:review}), and joint generation and filtering (\cref{sec:correction}).
The cross-clip loop (Fig.~\ref{fig:framework}b) updates executable rules from completed-run feedback for \mbox{subsequent development clips (\cref{sec:policy_update}).}

The generator takes a colored first frame $C$, a prompt $p_0$, and time-stamped sketches $\mathcal{S}=\{(S_j,t_j)\}_{j=1}^{K}$.
It produces $N$ frames at frame rate $f$, with sketch indices $k_j=ft_j$.
Corrective generation follows
\begin{equation}
    U_r=G(C,\mathcal{S},p_r;\lambda_r,z),
    \label{eq:generation}
\end{equation}
where $p_r$ is the executed prompt, $\lambda_r$ contains residual-scale and classifier-free-guidance settings~\cite{ho2022cfg}, and $z$ is shared initial noise.
We use ToonComposer~\cite{li2026tooncomposer} as $G$, keeping visual conditions and model weights fixed.

\subsection{Sketch-Grounded Prompt Refinement}
\label{sec:grounding}
Textual instructions and sparse sketches provide complementary guidance but may convey conflicting motion intentions or pose descriptions (Fig.~\ref{fig:motivation}a).
Sketch-Grounded Prompt Refinement (SGPR) uses the visual conditions to refine textual instructions before generation.
As shown in Fig.~\ref{fig:framework}a, SGPR uses the director to identify subjects, appearance, key poses, and temporal relationships from $C$, $\mathcal{S}$, and $p_0$.
The director separates supported content from uncertain details and contradicted descriptions, then revises action, direction, and timing into a grounded prompt core $p^\star$.
The initial video uses $p^\star$ with the colored first frame and original sketches.

SGPR uses feedback from video assessments to identify residual text--sketch inconsistencies and update corrective instructions.
The director writes a clause $\Delta p_r$ linked to a reviewed event or a supported motion constraint while retaining the grounded core.
For corrective generation, the executed prompt is
\begin{equation}
    p_r=p^\star\oplus\Delta p_r,
    \label{eq:prompt}
\end{equation}
where $\oplus$ denotes concatenation.
A semantic check verifies that revisions preserve the grounded action and exclude unsupported story content.
Across iterations, feedback refines motion constraints to better preserve coherent transitions between sketch keyframes.
In Fig.~\ref{fig:ablation-visual}a, \emph{Initial} uses $p^\star$, while \emph{Refinements 1--3} denote successive corrective generations of the same clip under a fixed policy.
The revisions specify the desired endpoint expression and add constraints on duplicate contours and mouth-shape continuity.

\subsection{Comparative Video Evaluation}
\label{sec:review}
Comparative review (Fig.~\ref{fig:framework}a) compares each candidate $V_r$ with the current best video $V_{r-1}^*$ to guide correction and selection.
Full-sequence reviews receive all frames of both videos in temporal order at native resolution; \cref{sec:exp} specifies initialization and frame-selection settings.
Focused inspection adds sketch windows, sequence ends, defect frames, and filtering changes.
Each non-initial sketch anchor defines
\begin{equation}
    \mathcal{W}_j=\{\max(1,k_j-3),\ldots,k_j\}.
    \label{eq:inspection}
\end{equation}
Sequence-end checks cover the first two and last four frames; defect checks cover observed peaks, event boundaries, and adjacent frames.
Videos sharing an unfiltered source are also checked at changed frames and their two-frame temporal neighborhoods.
At selected times, fixed center and corner regions cropped at matching coordinates from both videos form temporal panels without rescaling, exposing local noise and detail changes.

Reviews report defect events, condition adherence, absolute acceptability, and relative preference.
Events record spatiotemporal extent, visual evidence, and viewing impact; overlapping manifestations are merged to avoid repeated penalties.
Selection weighs defect reduction against motion coherence and visual detail, requiring matched evidence for explicit preferences.
Starting from the reviewed \mbox{initial video $V_0^*$,}
\begin{equation}
    V_r^*=
    \begin{cases}
        V_r, & \mathsf{Better}(J_r)=1,\\
        V_{r-1}^*, & \text{otherwise},
    \end{cases}
    \label{eq:selection}
\end{equation}
where $J_r$ is the review and $\mathsf{Better}$ denotes a valid, evidence-supported preference for $V_r$.
The director assesses absolute acceptability separately, allowing useful improvements with residual defects.
Unresolved events guide correction.

\begin{table*}[t]
  \centering
  \caption{\textbf{Quantitative comparison on 50 OpenAnimate clips.}
  AniHarness leads all five reference-based metrics, subject consistency (SC), and background consistency (BC).
  MS: motion smoothness; AQ: aesthetic quality.}
  \label{tab:comparison50}
  \begingroup
  \small
  \setlength{\tabcolsep}{3pt}
  \renewcommand{\arraystretch}{1.15}
  \begin{tabular*}{\textwidth}{@{\extracolsep{\fill}}lrrrrrrrrr@{}}
    \toprule
    & \multicolumn{5}{c}{Reference-based metrics} & \multicolumn{4}{c}{VBench metrics} \\
    \cmidrule(lr){2-6}\cmidrule(lr){7-10}
    Method & SSIM$\uparrow$ & PSNR$\uparrow$ & LPIPS$\downarrow$ & DISTS$\downarrow$ & CLIP-I$\uparrow$ & SC$\uparrow$ & MS$\uparrow$ & BC$\uparrow$ & AQ$\uparrow$ \\
    \midrule
    ToonCrafter~\cite{xing2024tooncrafter} & 0.5691 & 14.5523 & 0.4340 & 0.2193 & 0.8591 & 0.8370 & 0.9733 & 0.9158 & 0.5493 \\
    ToonCrafter~\cite{xing2024tooncrafter} $\rightarrow$ LVCD~\cite{huang2024lvcd} & 0.6503 & 17.1755 & 0.3882 & 0.2090 & 0.8817 & 0.8604 & 0.9835 & 0.9273 & 0.5670 \\
    ToonCrafter~\cite{xing2024tooncrafter} $\rightarrow$ AniDoc~\cite{meng2025anidoc} & 0.6437 & 16.4100 & 0.4328 & 0.2936 & 0.8512 & 0.8214 & 0.9894 & 0.9178 & 0.5251 \\
    ToonComposer~\cite{li2026tooncomposer} & 0.7269 & 19.1848 & 0.2544 & \underline{0.1226} & 0.9318 & 0.9387 & 0.9862 & 0.9528 & 0.6047 \\
    TPS~\cite{zhu2025tps} $\rightarrow$ ColorizeDiffusionXL~\cite{yan2026colorizediffusionxl} & 0.5181 & 13.4713 & 0.4832 & 0.2115 & 0.8712 & 0.8529 & 0.9748 & 0.9187 & \textbf{0.6178} \\
    TPS~\cite{zhu2025tps} $\rightarrow$ TimeColor~\cite{sadihin2026timecolor} & \underline{0.7595} & \underline{19.8510} & \underline{0.2409} & 0.1298 & \underline{0.9372} & \underline{0.9471} & \textbf{0.9943} & \underline{0.9607} & 0.5899 \\
    \midrule
    \textbf{AniHarness (Ours)} & \textbf{0.7607} & \textbf{20.4242} & \textbf{0.1964} & \textbf{0.1000} & \textbf{0.9492} & \textbf{0.9588} & \underline{0.9918} & \textbf{0.9622} & \underline{0.6076} \\
    \bottomrule
  \end{tabular*}
  \endgroup
\end{table*}

\subsection{Joint Generation and Filtering}
\label{sec:correction}
Policy control (Fig.~\ref{fig:framework}a) translates review feedback into an executable correction:
\begin{equation}
    a_r=(o_r,p_r,\lambda_r,\phi_r),
    \label{eq:action}
\end{equation}
where $o_r$ selects regeneration, filtering, regeneration followed by filtering, or stopping, and $\phi_r$ specifies the filter recipe.
The harness compiles the director's proposal $\hat a_r$ into this action:
\begin{equation}
    a_r=\operatorname{Compile}(\pi,x_r,\hat a_r).
    \label{eq:compile}
\end{equation}
Policy $\pi$ contains prioritized condition--action rules.
State $x_r$ records sketch layout, the best video's review, earlier attempts at the same repair target, and remaining budget.
The highest-priority applicable rule selects the operation and parameters.
Parameter control adjusts residual scale and CFG, coordinated with SGPR and filtering as needed.

Non-local means~\cite{buades2005nlm} suppresses visual noise in complete RGB frames over reviewed event intervals.
For unfiltered source $U$ and denoising operator $\mathcal{N}_{\phi}$,
\begin{equation}
    V[t]=(1-\alpha_t)U[t]
          +\alpha_t\mathcal{N}_{\phi}(U[t]),
    \label{eq:filter}
\end{equation}
where $\phi$ specifies the filter and $\alpha_t\in[0,1]$ controls temporal blending.
The filter recipe sets $\alpha_t$ within the permitted temporal support, with zero weights outside it and $\alpha_0=0$.
Each trial starts from the unfiltered native source and covers the full image, including contours.
The director selects a filter recipe within the temporal support fixed by \mbox{the experiment protocol.}

Filtering may use any validly reviewed candidate's unfiltered source from the same run.
The director reviews each unfiltered generation before deciding whether to filter it.
Filtered candidates receive separate comparative reviews, including corresponding unfiltered frames to assess denoising benefits and detail changes.
Generation and filtering have separate review budgets.
The loop returns $V^*$ when the director stops or the budgets permit no further correction.

\subsection{Harness Recursive Self-Improvement}
\label{sec:policy_update}
Harness Recursive Self-Improvement (Harness RSI; Fig.~\ref{fig:framework}b) optimizes $\pi$ through rule proposal, policy replay, and execution-based confirmation~\cite{xu2026videoharnessrsi,lee2026metaharness}.
Trajectories record director proposals, executed actions, reviews, and selection outcomes.
An updater uses current and recent trajectories to revise rule predicates, priorities, action routing, generation and filter settings, and stopping behavior.

A proposed policy $\pi'$ must cite supporting feedback and pass interface checks.
We replay $\pi$ and $\pi'$ on identical archived states and director proposals.
The parent must reproduce its recorded action, and the child must change at least one effective action.
Proposals that pass both checks become pending policies.

The pending policy is tested at an eligible decision in a subsequent development clip.
Parent and child actions are fixed before execution.
Both use the same conditions, director proposal, and initial noise.
Let $V^{\mathrm{p}}$ and $V^{\mathrm{c}}$ be their outcomes and $I_0$ the pre-test incumbent.
After reviewing the parent, one review compares the child with the resulting incumbent, the parent outcome, and $I_0$.
Confirmation requires valid comparisons establishing
\begin{equation}
    V^{\mathrm{c}}\succ V^{\mathrm{p}}
    \quad\text{and}\quad
    V^{\mathrm{c}}\succeq I_0,
    \label{eq:policy_confirmation}
\end{equation}
where $\succ$ denotes overall preference and $\succeq$ includes a tie.
A stopping action takes $I_0$ as its outcome.
Confirmed updates govern subsequent development clips; unconfirmed proposals leave $\pi$ unchanged.
Each clip retains its assigned policy throughout refinement.
Final evaluation freezes the confirmed policy and disables cross-clip updates.

\section{Experiments}
\label{sec:exp}
\begin{figure*}[t]
  \centering
  \includegraphics[width=\textwidth]{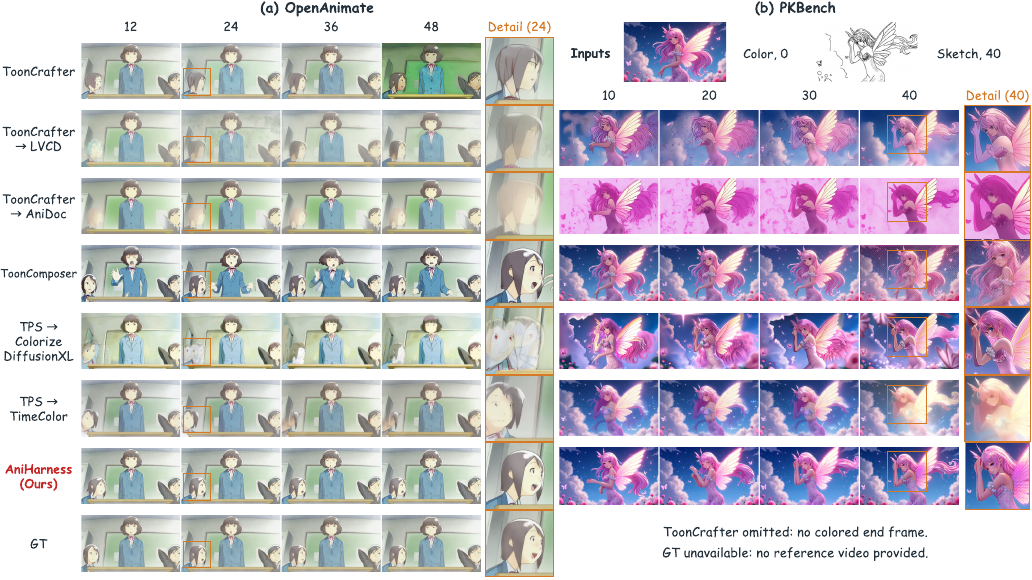}
  \caption{\textbf{Qualitative comparisons on OpenAnimate and PKBench.}
  (a) Temporal samples and matched crops show clearer character details and poses closer to the reference video.
  (b) AniHarness connects the colored first frame to the hand-drawn endpoint pose through coherent motion with distinct contours and reduced noise.
  Please zoom in to inspect image details.}
  \label{fig:qualitative-comparison}
\end{figure*}

\begin{figure*}[t]
  \input{figures/ablation_visual}
\end{figure*}

We evaluate AniHarness on OpenAnimate and PKBench using reference-based metrics, video-level assessment, and visual comparisons.

\subsection{Experimental Setup}

\paragraph{Dataset and Input Conditions.}
OpenAnimate~\cite{zhang2026instanceanimator} provides clips extracted from animation films and filtered Sakuga42M videos, together with sketches, captions, and reference images.
The source clips supply ground-truth color videos for reference-based evaluation.
We select 50 aligned color--sketch clips, equally split between film and sakuga sources.
Each OpenAnimate task generates 61 frames at 20 fps from a caption, the colored first frame, and sketches at indices 0 and 60, preserving source timestamps.
Aspect-ratio-preserving resizing and padding produce $832\times480$ inputs; reference-based evaluation removes padding and \mbox{restores source dimensions.}

PKBench~\cite{li2026tooncomposer} provides 30 artist-created scenes with hand-drawn keyframes and color references, representing sparse inputs from an animation workflow.
These scenes have no paired full-color ground-truth videos.
We generate 41 frames at 20 fps from a colored first frame and sketches at indices 0 and 40.

\paragraph{Policy Development.}
We train the policy over 307 clip-level trials using one to three sparse sketches at arbitrary temporal positions.
The policy is frozen before evaluation; the OpenAnimate development and comparison sets have disjoint source IDs.

\paragraph{Implementation.}
We keep all weights fixed, using ToonComposer~\cite{li2026tooncomposer} with Wan2.1-I2V-14B-480P~\cite{wan2025} for generation and GPT-6.1 Sol~\cite{openai2026gpt61sol} as director.
Initialization $V_0$ uses an SGPR-aligned prompt, 15 sampling steps, residual conditioning scale $1.0$, CFG $7.5$, and sigma shift $5$.
Each clip reuses saved initial noise and permits four generation reviews, including the initial review, plus two independent filtering reviews.
Comparative reviews receive every frame of both videos and matched temporal detail panels.
The director reviews unfiltered generations before selecting NLM recipes for the sketch-keyframe windows in \cref{eq:inspection}.

\paragraph{Comparison Methods.}
We compare six baselines: ToonCrafter~\cite{xing2024tooncrafter}, ToonComposer~\cite{li2026tooncomposer}, ToonCrafter~\cite{xing2024tooncrafter} sketch interpolation followed by LVCD~\cite{huang2024lvcd} or AniDoc~\cite{meng2025anidoc}, and TPS-Inbetween~\cite{zhu2025tps} followed by ColorizeDiffusionXL~\cite{yan2026colorizediffusionxl} or TimeColor~\cite{sadihin2026timecolor}.
Standalone ToonCrafter requires a colored last frame and is therefore evaluated only on OpenAnimate; its sketch-interpolation variants support both datasets.
PKBench baselines retain method-specific resolutions and restore the supplied first frame; AniHarness outputs remain at native $832\times480$ resolution.

\paragraph{Evaluation Metrics.}
Following previous works~\cite{meng2025anidoc,li2026tooncomposer}, we measure OpenAnimate fidelity using SSIM, PSNR, LPIPS, DISTS, and CLIP image similarity on lossless frames 1--59, excluding supplied endpoints.
Scores are averaged within clips, then equally across clips.
VBench~\cite{huang2024vbench} measures subject consistency (SC), motion smoothness (MS), background consistency (BC), and aesthetic quality (AQ) on complete output videos from both datasets.

\subsection{Comparison Results}
\label{sec:comparison-results}
\label{sec:qualitative}

On OpenAnimate, AniHarness leads all five reference-based metrics in \cref{tab:comparison50}, reducing LPIPS by $22.79\%$ relative to ToonComposer.
It also ranks first in VBench subject and background consistency and second in motion smoothness and aesthetic quality.
In Fig.~\ref{fig:qualitative-comparison}a, AniHarness preserves character details and spatial relationships, with poses closer to the ground-truth sequence.
ToonComposer produces sharp contours but alters poses or interactions; ToonCrafter exhibits duplicated contours and brightness changes, while its LVCD and AniDoc variants soften facial features and local contrast.
TPS-based pipelines introduce distorted geometry or color shifts.

On PKBench, Fig.~\ref{fig:qualitative-comparison}b shows progressive pose changes from the colored first frame toward the hand-drawn endpoint, with stable appearance and distinct contours.
ToonComposer shows a smaller pose change and visible grid-like noise near the endpoint, while the interpolation--colorization pipelines introduce color shifts, texture loss, or softened contours.
AniHarness ranks second across all four VBench dimensions and exceeds ToonComposer in motion smoothness (\cref{tab:pkbench}).
\setcounter{topnumber}{1}
\makeatletter
\global\@topnum=1\relax
\makeatother
\begin{table}[t]
  \centering
  \caption{\textbf{VBench evaluation on 30 PKBench scenes.}
  AniHarness ranks second across all four dimensions and exceeds ToonComposer in motion smoothness.}
  \label{tab:pkbench}
  \begingroup
  \scriptsize
  \setlength{\tabcolsep}{1.5pt}
  \renewcommand{\arraystretch}{1.1}
  \begin{tabular*}{\linewidth}{@{\extracolsep{\fill}}lrrrr@{}}
    \toprule
    Method & SC$\uparrow$ & MS$\uparrow$ & BC$\uparrow$ & AQ$\uparrow$ \\
    \midrule
    ToonCrafter~\cite{xing2024tooncrafter} $\rightarrow$ LVCD~\cite{huang2024lvcd} & 0.8528 & 0.9809 & 0.9176 & 0.6631 \\
    ToonCrafter~\cite{xing2024tooncrafter} $\rightarrow$ AniDoc~\cite{meng2025anidoc} & 0.8661 & 0.9850 & 0.9247 & 0.6565 \\
    ToonComposer~\cite{li2026tooncomposer} & \textbf{0.9398} & 0.9831 & \textbf{0.9620} & \textbf{0.7338} \\
    TPS~\cite{zhu2025tps} $\rightarrow$ ColorizeDiffusionXL~\cite{yan2026colorizediffusionxl} & 0.8296 & 0.9604 & 0.9169 & 0.6904 \\
    TPS~\cite{zhu2025tps} $\rightarrow$ TimeColor~\cite{sadihin2026timecolor} & 0.8993 & \textbf{0.9923} & 0.9366 & 0.6827 \\
    \midrule
    \textbf{AniHarness (Ours)} & \underline{0.9139} & \underline{0.9874} & \underline{0.9518} & \underline{0.7279} \\
    \bottomrule
  \end{tabular*}
  \endgroup
\end{table}

\begin{table}[t]
\captionsetup{type=table,hypcap=false}
\centering
\caption{\textbf{Component ablations and generation effort on 50 clips.}
SGPR and parameter control improve fidelity; Harness RSI reduces repair generations.
Regen. is the mean number of repair generations per clip, excluding initialization and filtering.}
\label{tab:ablation-components}
\begingroup
\scriptsize
\setlength{\tabcolsep}{1pt}
\begin{tabular*}{\linewidth}{@{\extracolsep{\fill}}lrrrrrr@{}}
\toprule
Setting & SSIM$\uparrow$ & PSNR$\uparrow$ & LPIPS$\downarrow$ & DISTS$\downarrow$ & CLIP-I$\uparrow$ & Regen.$\downarrow$ \\
\midrule
\textbf{AniHarness} & \underline{0.7607} & \textbf{20.4242} & \textbf{0.1964} & \underline{0.1000} & \underline{0.9492} & \underline{2.00} \\
w/o SGPR & 0.7598 & 19.9363 & 0.2205 & 0.1078 & 0.9400 & \textbf{1.94} \\
w/o parameter control & 0.7548 & 20.1189 & 0.2033 & 0.1033 & 0.9463 & 2.18 \\
w/o Harness RSI & \textbf{0.7610} & \underline{20.2461} & \underline{0.1980} & \textbf{0.0997} & \textbf{0.9511} & 2.28 \\
\bottomrule
\end{tabular*}
\endgroup

\end{table}

\subsection{Ablation Studies}
\label{sec:ablations}

\paragraph{Protocol.}
All component and initialization comparisons use the same 50 clips (25 film, 25 sakuga).
The four component variants share implementation, visual conditions, initial noise, review budgets, and reference metrics, so each comparison changes only the component under study.
The \emph{w/o SGPR} variant removes both initial prompt alignment and iterative edits, using the original caption throughout.
We evaluate one retained output per clip using the reference metrics defined above and report the mean number \mbox{of repair generations.}

\setcounter{topnumber}{1}
\makeatletter
\ifnum\@topnum>1
  \global\@topnum=1\relax
\fi
\makeatother
\begin{figure}[t]
  \input{figures/initial_refinement}
  \par\vspace{\floatsep}
\captionsetup{type=table,hypcap=false}
\centering
\caption{\textbf{SGPR initialization and subsequent refinement on 50 clips.}
Raw and aligned $V_0$ are single-pass outputs using original and SGPR-aligned prompts, respectively.
Closed-loop refinement improves fidelity beyond SGPR initialization.}
\label{tab:ablation-initial}
\begingroup
\scriptsize
\setlength{\tabcolsep}{1.5pt}
\begin{tabular*}{\linewidth}{@{\extracolsep{\fill}}lrrrrr@{}}
\toprule
Setting & SSIM$\uparrow$ & PSNR$\uparrow$ & LPIPS$\downarrow$ & DISTS$\downarrow$ & CLIP-I$\uparrow$ \\
\midrule
Raw $V_0$ & 0.7436 & 19.4322 & 0.2382 & 0.1137 & 0.9361 \\
Aligned $V_0$ & \underline{0.7592} & \underline{20.1636} & \underline{0.2036} & \underline{0.1034} & \underline{0.9475} \\
AniHarness & \textbf{0.7607} & \textbf{20.4242} & \textbf{0.1964} & \textbf{0.1000} & \textbf{0.9492} \\
\bottomrule
\end{tabular*}
\endgroup

\end{figure}

\begin{figure}[!b]
  \input{figures/filter_detail}
  \par\vspace{\floatsep}
\captionsetup{type=table,hypcap=false}
\centering
\caption{\textbf{Selective NLM filtering within sketch-keyframe windows.}
Eleven before/after filtering pairs from nine source clips show lower mean LPIPS and DISTS.}
\label{tab:ablation-local}
\begingroup
\small
\setlength{\tabcolsep}{1pt}
\begin{tabular*}{\linewidth}{@{\extracolsep{\fill}}lrrrrr@{}}
\toprule
 & SSIM$\uparrow$ & PSNR$\uparrow$ & LPIPS$\downarrow$ & DISTS$\downarrow$ & CLIP-I$\uparrow$ \\
\midrule
Before & 0.73337 & 20.99283 & 0.18275 & 0.09712 & \textbf{0.95921} \\
After & \textbf{0.73646} & \textbf{20.99753} & \textbf{0.17897} & \textbf{0.09639} & 0.95827 \\
Change & +0.42\% & +0.00470 & -2.07\% & -0.75\% & -0.10\% \\
\bottomrule
\end{tabular*}
\endgroup

\end{figure}

\paragraph{Sketch-Grounded Prompt Refinement.}
Removing SGPR (\cref{sec:grounding}) causes the largest mean LPIPS and DISTS increases among component variants (\cref{tab:ablation-components}).
Fig.~\ref{fig:ablation-visual}a shows initialization and three refinements: feedback clarifies the endpoint expression, then constrains duplicate contours and mouth-shape continuity, recovering a more pronounced open-mouth expression.
The excerpts show increasingly specific expression and motion constraints; this example is largely stable after Refinement~2.

\paragraph{Parameter Control.}
The \emph{w/o parameter control} variant fixes sketch-conditioning scale and CFG at $1$ and $7.5$, \mbox{retaining} the filtering branch of joint generation and filtering (\cref{sec:correction}).
Parameter control improves mean perceptual fidelity (\cref{tab:ablation-components}) and clarifies character contours and \mbox{clothing details (\cref{fig:ablation-visual}).}

\paragraph{Harness Recursive Self-Improvement.}
The \emph{w/o Harness RSI} variant retains the initial two-rule policy instead of the seven-rule policy obtained through Harness RSI (\cref{sec:policy_update}).
Both are frozen with identical tools and review budgets to isolate rule transfer.
The policy learned through Harness RSI improves mean PSNR and LPIPS, while the initial policy leads SSIM, DISTS, and CLIP image similarity (\cref{tab:ablation-components}).
Repair generations decrease from $2.28$ to $2.00$ per clip ($12.28\%$), and the visual example shows fewer local color artifacts and closer appearance agreement with GT (\cref{fig:ablation-visual}).
This reduces generation effort under the same review budget while preserving broadly comparable reference-based quality.

\paragraph{SGPR Initialization and Closed-Loop Refinement.}
\Cref{tab:ablation-initial} compares single-pass and final outputs under identical visual conditions.
Raw $V_0$ comes from \emph{w/o SGPR}; aligned $V_0$ uses the initial alignment step of SGPR and is shared by AniHarness, \emph{w/o parameter control}, and \emph{w/o Harness RSI}.
This comparison separates improvements obtained before the first generation from those enabled by reviewing generated content.
SGPR initialization improves all five mean fidelity metrics and accounts for most of the LPIPS reduction from raw generation.
Closed-loop refinement further improves all five mean fidelity metrics.
\Cref{fig:initial-refinement} illustrates artifact reduction through alignment and further appearance improvement through refinement.

\paragraph{NLM Filtering.}
The director invokes NLM selectively based on video-review feedback, so not every clip undergoes filtering.
\Cref{tab:ablation-local} evaluates 11 before/after filtering pairs from nine source clips; some clips contribute multiple trials.
Each pair compares a filtered candidate with its unfiltered source.
Filtering uses strength 1 or 2 and blending coefficient $0.5$; evaluation covers frames 57--60.
We average pairs within each source clip, then weight the nine clips equally.
NLM improves mean LPIPS, DISTS, and SSIM; PSNR is nearly unchanged and CLIP image similarity slightly decreases.
The visual examples in \cref{fig:filter-detail} show reduced grid-like noise with distinct structural outlines on two additional clips.
These examples use $h=h_{\mathrm{Color}}=2$ and blending coefficient $1$ over frames $1\!-\!60$.

\FloatBarrier
\section{Conclusion}
\label{sec:conclusion}

AniHarness closes the loop between sparse-sketch animation generation, video assessment, and corrective inference.
Its vision-language director aligns prompts, adjusts generation parameters, and coordinates optional filtering, while cross-clip feedback updates executable rules without changing model weights.
OpenAnimate comparisons show improved perceptual fidelity; PKBench examples illustrate coherent motion from the colored first frame to hand-drawn endpoint poses.
Visual comparisons and paired NLM diagnostics show reduced noise with \mbox{distinct structural boundaries.}
\looseness=1

\par

\end{document}